\documentclass{article}
\PassOptionsToPackage{numbers,sort&compress}{natbib}
\IfFileExists{neurips_2026.sty}{%
  \usepackage[preprint]{neurips_2026}
}{%
  \usepackage[margin=1in]{geometry}
  \usepackage{natbib}
  \PackageWarningNoLine{LevUCB}{NeurIPS style missing; using article layout}
}
\usepackage[utf8]{inputenc}
\usepackage[T1]{fontenc}
\usepackage{amsmath,amssymb,amsthm}
\usepackage{booktabs,multirow,makecell}
\usepackage{algorithm,algorithmic}
\usepackage{graphicx,subcaption,wrapfig}
\usepackage{microtype,xcolor,enumitem}
\usepackage{url}
\usepackage{hyperref}
\usepackage{caption}

\usepackage{tikz}
\usetikzlibrary{arrows.meta, calc, positioning, decorations.pathreplacing}

\newtheorem{theorem}{Theorem}[section]
\newtheorem{lemma}[theorem]{Lemma}
\newtheorem{proposition}[theorem]{Proposition}

\theoremstyle{definition}

\theoremstyle{remark}

\DeclareMathOperator{\tr}{tr}
\newcommand{\R}{\mathbb{R}}
\newcommand{\LevUCB}{{LevUCB}}
\newcommand{\DataMask}{{DataMask}}
\newcommand{\Quad}{{Quad}}
\newcommand{\FastLev}{{FastLev}}

\title{LevUCB: Data Selection with Sample-Level Semantic Exploration for Language Model Pretraining}
\author{%
  Zailin Ma$^{1,2}$\thanks{Email: mazailin@stu.pku.edu.cn. Work done during an internship at Wizard Intelligence Learning Lab.} \qquad
  Quzhe Huang$^{2}$ \qquad
  Yujun Li$^{2}$ \qquad
  Yaodong Yang$^{1}$\thanks{Corresponding author: yaodong.yang@pku.edu.cn} \\[1em]
  $^{1}$Peking University \qquad
  $^{2}$Wizard Intelligence Learning Lab
}

\begin{document}
\maketitle

\begin{abstract}
Enhancing dataset diversity on top of quality-based data selection has long been a critical challenge in pre-training Large Language Models (LLMs). Existing joint data selection approaches either rely on clustering for coarse-grained diversity modeling, or achieve finer sample-level granularity at the cost of training an auxiliary learning algorithm to recompute sampling weights across the entire dataset. To address these issues, we propose LevUCB, a simple, learning-free, sample-level joint data selection method that incorporates quality with statistical leverage score in an Upper Confidence Bound (UCB) formulation to iteratively select top-scoring samples, simultaneously optimizing for subset quality and diversity. Under a 100B-token training budget with a 1.1B-parameter model, applying LevUCB built upon the DCLM-fastText quality score consistently outperforms existing joint selection and the pure-quality baselines across three distinct evaluation domains. Specifically, compared to DCLM-fastText, LevUCB improves accuracies on general language tasks by 0.62\% and reduces bits-per-byte ($\times 10^{-2}$) by 0.30 and 0.11 on code and math tasks, respectively. Furthermore, our algorithm yields a more scalable diversity-only selection paradigm, FastLev, which accelerates over the existing method Lev by $10.28\times$ while achieving stronger diversification performance. These findings establish LevUCB as an efficient, scalable, and principled solution for data selection in large-scale LLM pre-training.
\end{abstract}

\section{Introduction}

Large language models (LLMs) have demonstrated remarkable proficiency across a wide range of complex tasks. Recent findings show that these performance gains are increasingly driven by advancements in data curation pipelines rather than architectural evolution alone~\citep{deepseekai2026deepseekv41flashpushinglimitskv}. This trend underscores the critical importance of high-quality data curation over large-scale corpora such as CommonCrawl (CC)~\citep{soldaini2024dolmaopencorpustrillion,penedo2023refinedweb}. A prevailing paradigm involves assigning a quality score to each sample and filtering to retain high-scoring examples~\citep{joulin2016bagtricksefficienttext,soldaini2024dolma,wettig2024qurating,penedo2024fineweb}. While quality filtering yields strong performance on mainstream language benchmarks, recent studies reveal that quality scorers can induce systematic under-recall across underrepresented domains. For instance, \cite{ma2026towards} demonstrate that applying various open-source quality scorers to CC results in substantially lower recall on code-domain data compared to diversity-based selection methods, ultimately degrading downstream code modeling capabilities relative to models pre-trained on sufficiently diversified corpora.

To mitigate these issues, researchers have explored extensive diversity-oriented selection strategies. Early approaches focused solely on maximizing subset diversity~\citep{shao2024balanceddatasamplinglanguage,fan2025combatting,liu2025quadmix,wettig2025organize,ma2026towards}, yet models trained on such subsets underperformed quality-based baselines on downstream tasks~\citep{sachdeva2026askllm}. More recently, studies treat data diversity more as an orthogonal dimension to quality, seeking joint selection frameworks that balance both criteria. For instance, Quad~\cite{zhang2025harnessing} partitions the corpus into clusters and enforces inter-cluster balance during quality selection, but this coarse-grained formulation fails to achieve sample-level diversity within individual clusters. Alternatively, DataMask and Spokes~\cite{fan2025joint,lee2026spokesoptimizingdiversepretraining} formulate a linear combination of quality and diversity scores as their direct optimization objective. However, both methods require an auxiliary learning algorithm to recompute sampling weights across the entire dataset, introducing additional engineering complexity such as parameter tuning at scale.

\begin{figure}[tbp]
\begin{center}
\includegraphics[width=\textwidth]{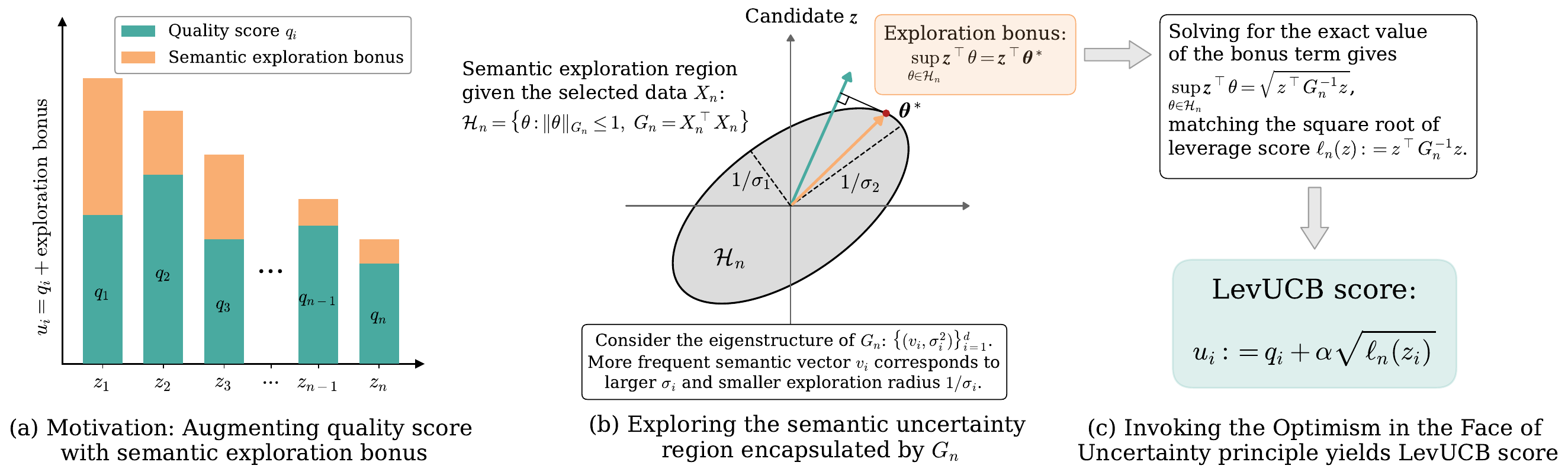}
\end{center}
\caption{\LevUCB{} enhances dataset diversity on top of quality filtering\\ by incorporating a semantic exploration bonus.}
\label{fig:levucb_overview}
\end{figure}

Motivated by these limitations, we propose \textbf{LevUCB}, a learning-free data selection algorithm that augments quality scores with a semantic exploration bonus, enabling sample-level diversity enhancement via simple greedy selection. To measure the exploration bonus of each candidate, we construct the Gram matrix from the embeddings of the currently selected samples to characterize the certainty along different semantic directions. Grounded in the \emph{Optimism in the Face of Uncertainty} (OFU) principle from linear contextual bandits, we formulate the exploration bonus as the maximum inner-product projection of a candidate embedding onto the ellipsoid region represented by the Gram matrix. An algebraic derivation reveals that this value matches exactly the square root of the ridge leverage score, yielding the closed-form {LevUCB} score for greedy selection (Figure~\ref{fig:levucb_overview}). By iteratively computing the {LevUCB} scores and greedily admitting the top-scoring samples into the selected subset, our framework achieves a principled, sample-level balance between data quality and diversity.

We empirically validate the effectiveness of {LevUCB} through extensive pre-training experiments on CommonCrawl. Models pre-trained on subsets curated by {LevUCB} consistently outperform competing joint selection baselines across benchmarks of three distinct domains, establishing {LevUCB} as a superior joint selection paradigm for enhancing quality filtering. Specifically, compared to the quality-only baseline DCLM-fastText, {LevUCB} improves average accuracy on general language tasks by $0.62\%$ while reducing bits-per-byte ($\times 10^{-2}$) by $0.30$ and $0.11$ on code and math benchmarks, respectively. Furthermore, by exploiting algebraic rank-1 inverse matrix updates, we substantially accelerate the iterative computation of leverage scores, yielding a faster and stronger diversity-only variant termed \textbf{FastLev}. Empirically, {FastLev} improves dataset diversity by $4.54\%$ in Vendi Score while achieving a $10.28\times$ speedup in runtime over the existing {Lev} baseline. Our contributions are summarized as follows.
\begin{itemize}[leftmargin=1.4em, itemsep=0pt, topsep=0pt]
  \item We introduce \textbf{LevUCB}, a scalable and learning-free data selection method that enhances quality filtering with superior dataset diversity. We illustrate the intuition behind this approach (Figure~\ref{fig:levucb_overview}), and provide theoretical analyses demonstrating how leverage scores prioritize diverse samples from both geometric and spectral perspectives (Proposition~\ref{prop:logdet} and Proposition~\ref{lem:spectral}).
  \item We empirically demonstrate that {LevUCB} achieves state-of-the-art performance among existing joint selection methods. Built atop the DCLM-fastText scorer, {LevUCB} consistently outperforms competing baselines such as DataMask and Quad across three distinct downstream domains: text understanding, code, and mathematics, substantially strengthening the quality-only strategy.
  \item The diversity-only variant of our method, \textbf{FastLev}, improves curated dataset diversity over the strong existing baseline {Lev} by $4.54\%$ in Vendi Score while achieving a $10.28\times$ empirical runtime speedup, establishing it as the leading diversification method to date.
\end{itemize}

\section{Preliminaries}
\subsection{Problem statement}
Let $\mathcal D=\{c_1,\ldots,c_D\}$ be a corpus of documents. Let $\phi$ be an embedding model  that maps each document to a vector $z_i=\phi(c_i)\in\R^d$, with $\|z_i\|_2=1$. And let $q$ be a quality scorer that maps each document to a score $q_i=q(c_i) \in [0,1]$, with larger values interpreted as better quality. Given a selection ratio $\alpha\in(0,1]$, the targeted document budget is $K=\lceil\alpha D\rceil$. Formally, we aim to perform finite-budget data selection using the aforementioned ingredients. The objective is to curate a subset $\mathcal{S} \subset \mathcal{D}$ such that both the overall quality and semantic diversity of the selected data are robustly guaranteed.

\subsection{Related work}

Existing approaches encourage diversity through balanced cluster sampling~\citep{shao2024balanceddatasamplinglanguage}, domain organization~\citep{wettig2025organize}, or geometric criteria such as feature decorrelation in DiSF~\citep{fan2025combatting} and leverage-based subspace expansion in Lev~\citep{ma2026towards}. These methods characterize coverage at different granularities, but optimizing diversity alone need not preserve document quality~\citep{sachdeva2026askllm}. This motivates joint selection frameworks that explicitly account for both criteria. Existing joint selection methods follow two main routes. Quad~\citep{zhang2025harnessing} balances quality and exploration across clusters, while QuaDMix~\citep{liu2025quadmix} adjusts sampling using quality and domain labels; their diversity signals operate at the group level. DataMask~\citep{fan2025joint} and Spokes~\citep{lee2026spokesoptimizingdiversepretraining} instead optimize document-level selection weights through policy gradients and exponentiated gradients, respectively. Our \LevUCB{} augments fixed quality scores with an adaptive leverage-based bonus, enabling sample-level semantic exploration without clustering or auxiliary weight optimization.

\section{Method}

\subsection{Optimism in the face of semantic uncertainty}
\label{sec:optimism}
We formulate data selection through the lens of linear contextual bandits and online learning. A core algorithmic paradigm in these fields is \emph{Optimism in the Face of Uncertainty} (OFU), which balances exploiting known high-quality actions against exploring uncertain directions in feature space. Guided by this insight, we introduce a semantic exploration bonus into the quality score formulation, aiming to achieve enhanced diversity in the curated subset.

Let $X_n\in\mathbb{R}^{n\times d}$ denote the embedding matrix of the $n$ documents selected so far, where each row is a unit-norm document representation. For a small regularization parameter $\lambda>0$, we define the regularized Gram matrix as
\begin{equation}
 G_n = X_n^\top X_n + \lambda I_d.
 \label{eq:leverage}
\end{equation}
For a document $c$ with its quality score $q(c)$ and embedding vector $\phi(c)$, we model its true utility as potentially deviating from $q(c)$ along under-explored semantic directions. Accordingly, we define the potential utility as $h_\theta(c) = q(c) + \phi(c)^\top\theta$, where $\theta$ is to explore within the semantic space constrained by the selected data. Specifically, given the Gram matrix $G_n$ of the selected subset and any exploration radius $\alpha_n \geq 0$, we define the exploration space $\mathcal{H}_n$ as an ellipsoidal region $\|\theta\|_{G_n} \leq \alpha_n$, where $\|\theta\|_{G_n} = \sqrt{\theta^\top G_n \theta}$. This region captures the semantic uncertainty encapsulated by $G_n$, providing a principled semantic exploration space for the parameter vector $\theta$. We provide an intuitive illustration of this region in Figure~\ref{fig:levucb_overview}. Invoking the OFU principle, which evaluates each candidate by its most optimistic plausible utility within the exploration space, yields a closed-form Upper Confidence Bound (UCB) selection score as follows.
\begin{proposition}[Optimistic envelope]
\label{prop:ofu}
For every candidate $c$ with embedding $z = \phi(c)$,
\begin{equation}
 \sup_{h\in\mathcal{H}_n} h(c)
 = q(c) + \sup_{\|\theta\|_{G_n}\leq \alpha_n} z^\top\theta
 = q(c) + \alpha_n\sqrt{z^\top G_n^{-1} z}.
 \label{eq:ofu}
\end{equation}
\end{proposition}

Building upon this derivation, we define the ridge leverage score of an embedded candidate sample $z = \phi(c) \in \mathbb{R}^d$ with respect to $X_n$ as 
\begin{equation}
 \ell_n^\lambda(z) = z^\top G_n^{-1} z.
\end{equation}
The unified \textbf{LevUCB} selection score is then defined as
\begin{equation}
 u_n(c) = q(c) + \alpha_n\sqrt{\ell_n^\lambda(\phi(c))}.
 \label{eq:score}
\end{equation}
In practice, we adopt the logarithmic schedule $\alpha_n = \beta\log(n+1)$ with a tunable exploration coefficient $\beta \geq 0$ as a lightweight heuristic: it gradually scales up the exploration range as the selected subset grows, while allowing the overall bonus to attenuate once semantic directions become well covered.

\paragraph{Sketch of the selection process.} Starting with an empty set $\mathcal{S}$, we iteratively compute the inverse regularized Gram matrix corresponding to $\mathcal{S}$ and the leverage scores of all candidate samples, select the sample with the highest unified score to append to $\mathcal{S}$, and repeat this procedure until the sample budget is exhausted (full description in Algorithm \ref{alg:leverage_sampling}).

\paragraph{Distinction from prior leverage score definitions.} 
In prior work~\citep{ma2026towards}, the leverage score is defined as $\ell_n^\lambda(z) = z^\top \bigl(\frac{1}{n} X_n^\top X_n + \lambda I_d\bigr)^{-1} z$. We highlight that the formulation derived from our OFU principle naturally omits the $1/n$ normalization factor applied to $X_n^\top X_n$ in the existing definition. We show that this simple modification is beneficial in three aspects: it preserves the effectiveness of identifying diversified samples (Section~\ref{sec:diversity_gain}), enables more computationally efficient leverage updates (Section~\ref{sec:updates}), and provides stronger sample-level diversity signals (Section~\ref{sec:main_results}).

\subsection{How leverage score prioritizes diversified samples?}
\label{sec:diversity_gain}
Having established how ridge leverage scores emerge from optimistic exploration, we next examine why they represent diversity gains from both geometric and spectral perspectives.

\begin{proposition}[Log-determinant marginal gain]
\label{prop:logdet}
For $G_n\succ 0$ and any candidate $z$,
\begin{equation}
 \log\det(G_n + zz^\top) - \log\det G_n
 = \log\bigl(1 + \ell_n^\lambda(z)\bigr).
 \label{eq:logdet}
\end{equation}
\end{proposition}
This proposition links leverage scores directly to regularized volumetric spread in the embedding space~\citep{smith2025geometric}. Because $\log(1+x)$ is strictly increasing, ranking candidates by $\ell_n^\lambda(z)$ is equivalent to ranking them by their marginal log-determinant gain. Therefore, samples with higher leverage scores contribute more to the volumetric increase in the high-dimensional semantic space.

To understand how this geometric gain operates across individual semantic dimensions without requiring coarse clustering, we decompose $G_n$ in its eigenbasis.

\begin{proposition}[Spectral interpretation]
\label{lem:spectral}
Let $X_n^\top X_n = V\operatorname{diag}(\sigma_1^2,\ldots,\sigma_d^2)V^\top$, including zero eigenvalues, and let $\widetilde{z} = V^\top z$. Because the embedding vectors are unit vectors, we have
\begin{equation}
 \ell_n^\lambda(z) = \sum_{j=1}^d \frac{\widetilde{z}_j^2}{\sigma_j^2 + \lambda},
 \qquad \sum_{j=1}^d \sigma_j^2 = n,
 \qquad \sum_{j=1}^d \widetilde{z}_j^2 = 1.
 \label{eq:spectral}
\end{equation}
\end{proposition}
Each eigenvector $v_j$ represents a latent semantic principal component of the selected subset, while its corresponding eigenvalue $\sigma_j^2$ measures the accumulated \emph{semantic frequency} (effective sample mass) already collected along $v_j$. Since $\sum_{j=1}^d \sigma_j^2 = n$, the inverse weight $(\sigma_j^2 + \lambda)^{-1}$ acts as an adaptive, continuous inverse-frequency filter:

$\bullet$ \textbf{Dominant semantic directions ($\sigma_j^2 = \Theta(n)$):} When a semantic component has already been heavily sampled (e.g., its accumulated energy scales linearly with $n$), suppressing its spectral weight to $(\sigma_j^2 + \lambda)^{-1} = \Theta(1/n) \ll 1$. Candidates aligned primarily with these saturated directions receive negligible exploration bonuses.

$\bullet$ \textbf{Sparse or unvisited directions ($\sigma_j^2 \approx 0$):} Conversely, when a semantic component is rare or completely absent from the current subset, its eigenvalue remains near zero. For a small regularization parameter (e.g., $\lambda = 10^{-5}$), the corresponding weight amplifies to $(\sigma_j^2 + \lambda)^{-1} \approx 1/\lambda \gg 1$.

Through this spectral weighting mechanism, $\ell_n^\lambda(z)$ automatically identifies and up-weights candidates whose semantic mass is concentrated on sparse principal components, achieving fine-grained, sample-level diversity without explicit cluster assignments.

\subsection{Faster computation of inverse Gram matrices and leverage updates}
\label{sec:updates}
As the reference embedding matrix $X_n$ grows during the selection process, updating the leverage scores requires recomputing the inverse Gram matrix every time a new sample is appended, which incurs a repetitive $O(d^3)$ computational cost. However, we observe that appending a new sample corresponds to a rank-1 update of the Gram matrix. By leveraging the Sherman--Morrison identity, we reduce the computational cost of the inverse Gram matrix to $O(d^2)$ time per step, further improving computational efficiency over existing approaches~\citep{ma2026towards}.

Specifically, suppose that a new sample $z^*$ is selected and appended to $X_n$. We then have $G_{n+1} = G_n + z^*(z^*)^\top$, and for every candidate sample $z$, the updated leverage score is given by $\ell_{n+1}^\lambda(z) = z^\top G_{n+1}^{-1}z$. To compute them efficiently, we first recall the standard rank-1 matrix inversion formula:

\begin{lemma}[Sherman--Morrison identity]
\label{SMW}
For any positive definite matrix $G \succ 0$ and vector $z$,
\begin{equation}
 (G + zz^\top)^{-1}
 = G^{-1} - \frac{G^{-1}zz^\top G^{-1}}{1 + z^\top G^{-1}z}.
 \label{eq:smw}
\end{equation}
\end{lemma}

Applying this identity to $G_{n+1}$ and $\ell_{n+1}^\lambda(z)$, we obtain the following update rules:
\begin{theorem}
\label{updateG}
Let $z^*$ be the embedding vector of the next selected sample and $g = G_n^{-1}z^*$. Then
\begin{align}
 G_{n+1}^{-1} &= G_n^{-1} - \frac{gg^\top}{1 + \ell_n^\lambda(z^*)}, \label{eq:inverse_update}\\
 \ell_{n+1}^\lambda(z) &= \ell_n^\lambda(z)
 - \frac{(z^\top g)^2}{1 + \ell_n^\lambda(z^*)},
 \label{eq:leverage_update}
\end{align}
\end{theorem}

In the former formulation in~\citep{ma2026towards}, the transition from $\frac{1}{n} X_n^\top X_n$ to $\frac{1}{n+1} X_{n+1}^\top X_{n+1}$ is not a rank-1 update because of the increase of the normalization factor, which hinders the application of Sherman--Morrison indentity. To distinguish our faster approach from the existing leverage score sampling method presented in \citep{ma2026towards}, we will additionally present a pure-diversity sampling algorithm in the next section.

\section{Algorithm}

Given a corpus $\mathcal{D} = \{c_1, \ldots, c_D\}$, we prepare in prior the embedding vector and quality score for each document using $\phi$ and $q$, respectively. The corpus is then partitioned into distinct batches of size $B$, and the selection algorithm is executed on each individual batch. For each batch, we initialize $\mathcal{S}$ as an empty set. At each step, we compute the leverage score of every candidate sample relative to $\mathcal{S}$, evaluate the unified score, and select the highest-scoring sample to append to $\mathcal{S}$. We then update the inverse Gram matrix and the leverage scores of all candidate samples according to Theorem~\ref{updateG}. This procedure is repeated until the selection budget is exhausted. 

In the practical implementation of our algorithm, we additionally incorporate two key rules. First, we apply a uniform normalization to the quality scores. Because different quality scorers often induce varying score distributions, we pre-sort the samples and feed their quantile values as the quality scores input to the algorithm. Second, we establish a quality quantile threshold $\rho$, which restricts the algorithm to select samples exclusively from the candidate pool whose quality scores rank within the top $\rho$ proportion. The purpose of this design is to filter out low-quality samples that happen to exhibit high diversity scores. We provide a complete description of \LevUCB{} in Algorithm \ref{alg:leverage_sampling}. Additionally, if setting all quality scores as zero, we obtain a pure diversity-oriented method, termed \FastLev{}, for which we provide a complete description in Algorithm \ref{alg:fastlev_sampling} in the appendix.

\begin{algorithm}[tbp]
\caption{LevUCB}
\label{alg:leverage_sampling}
\small
\begin{algorithmic}[1]
\STATE \textbf{Input:} Sample embeddings $\{z_i\}_{i=1}^D$, sample quality scores $\{q_i\}_{i=1}^D$, selection ratio $\alpha$, batch size $B$, regularization parameter $\lambda>0$, diversity coefficient $\beta\geq0$, quality truncation threshold $\rho\in[\alpha,1]$
\STATE Partition indices into batches $\{\mathcal B_m\}_{m=1}^M$ of size $B$
\STATE $\mathcal S\leftarrow\emptyset$
\FOR{each batch $\mathcal B_m$}
  \STATE $\mathcal E\leftarrow$ top-$\lceil\rho|\mathcal B_m|\rceil$ indices by $q_i$ \COMMENT{quality truncation}
  \STATE $\mathcal S_m\leftarrow\emptyset$, $H\leftarrow\lambda^{-1}I_d$, $\ell_i\leftarrow1/\lambda$ for $i\in\mathcal E$ \COMMENT{initialization}
  \WHILE{$|\mathcal S_m|<\lceil\alpha B\rceil$}
    \STATE $u_i\leftarrow q_i+\beta\log(|\mathcal S_m|+1)\sqrt{\ell_i}$ for $i\in\mathcal E\setminus\mathcal S_m$ \COMMENT{compute unified scores}
    \STATE $j\leftarrow$ top-scored index in $\mathcal E\setminus\mathcal S_m$ 
    \STATE $g\leftarrow Hz_j$, $\delta\leftarrow1+z_j^\top g$ 
    \STATE $\ell_i\leftarrow\ell_i-(z_i^\top g)^2/\delta$ for all $i\in\mathcal E$ \COMMENT{update leverage scores}
    \STATE $H\leftarrow H-gg^\top/\delta$ \COMMENT{update inverse Gram matrix}
    \STATE $\mathcal S_m\leftarrow\mathcal S_m\cup\mathcal \{j\}$ \COMMENT{update selected subset}
  \ENDWHILE
  \STATE $\mathcal S\leftarrow\mathcal S\cup\mathcal S_m$
\ENDFOR
\STATE \textbf{return} $\mathcal S$
\end{algorithmic}
\end{algorithm}

\section{Experiments}
\label{sec:experiments}
\subsection{Setup}
\paragraph{Datasets.}
Our pretraining corpus consists of three domains: web, code, and math. We perform different data selection methods on the web corpus, while additionally incorporating appropriate proportions of code and math data into the pretraining mixture to establish basic code and mathematical capabilities of the pre-trained model for evaluation. For web data, we process a \textbf{CommonCrawl (CC)} dump with \texttt{datatrove}, following heuristic filtering and deduplication steps similar to FineWeb~\citep{penedo2024fineweb}. For code, we use a subset of \textbf{StarCoderData}~\citep{li2023starcoder} restricted to six languages: Python, Java, JavaScript, Go, PHP, and Ruby. For math, we use \textbf{UltraData-Math-L1}~\citep{wang2026datasciencetechnologyagi}, the first tier of the math subcategory of UltraData. All of these sources serve as raw natural text corpora without quality filtering or LLM-based rewriting.

\paragraph{Models.}
For pretraining experiments, we adopt the Llama-style architecture~\citep{grattafiori2024llama3herdmodels,zhang2024tinyllamaopensourcesmalllanguage} with an adapted 1.1B-parameter configuration. We pretrain the model from scratch on a total data budget of 100B tokens and evaluate the final checkpoint. We provide a detailed training configuration in Appendix~\ref{model_details}. For the embedding model, we adopt Qwen3-Embedding-0.6B~\citep{zhang2025qwen3} to compute the embedding vector of each sample in the corpora, where the embedding dimension is $d=1024$.

\paragraph{Baselines.}
We categorize the baseline methods into four categories. Specifically, \textbf{Random} denotes uniform random sampling. Diversity-oriented methods include \textbf{DiSF}~\citep{fan2025combatting}, \textbf{Lev}~\citep{ma2026towards}, and our \textbf{FastLev}. Quality-based methods comprise two quality scorers, \textbf{DCLM-fastText}~\citep{li2024datacomp} and \textbf{Qurater-edu}~\citep{wettig2024qurating}. Finally, we include two joint selection methods, \textbf{DataMask}~\citep{fan2025joint} and \textbf{Quad}~\citep{zhang2025harnessing} to directly compare with our \textbf{LevUCB}. Each method selects a $40\%$ subset from the same CommonCrawl dump.

\paragraph{Evaluations.}
We conduct evaluations using the OLMES framework~\citep{gu2025olmes}. For general language (text) evaluation, we include 15 tasks spanning three categories: \textbf{reading comprehension} (RACE-M, RACE-H~\citep{lai2017race}, SQuAD~\citep{rajpurkar2016squad}, DROP~\citep{dua2019drop}), \textbf{world knowledge} (Natural Questions~\citep{kwiatkowski2019natural}, KQA Pro~\citep{cao2022kqa}, Jeopardy (from Olmo 3)~\citep{olmo2026olmo3}, SciQ~\citep{sciq2017}, MedQA-en~\citep{jin2021disease}), and \textbf{commonsense reasoning} (ARC-Challenge~\citep{clark2018think}, WinoGrande~\citep{sakaguchi2020winogrande}, HellaSwag~\citep{zellers2019hellaswag}, PIQA~\citep{bisk2020piqa}, CommonSenseQA~\citep{talmor2019commonsenseqa}, Social IQa~\citep{sap2019socialiqa}). We define \textbf{Text mean} as the arithmetic mean of accuracies across these 15 tasks. For code evaluation, we employ HumanEval~\citep{chen2021evaluating} alongside six Multilingual MBPP tasks from the MultiPL-E benchmark~\citep{cassano2022multiplescalableextensibleapproach}, covering the six programming languages included in our pretraining corpus: Python, Ruby, Go, Java, JavaScript, and PHP. For mathematical evaluation, we adopt MATH~\citep{hendrycksmath2021}, which encompasses seven distinct subjects: algebra, counting and probability, geometry, intermediate algebra, number theory, prealgebra, and precalculus. Finally, \textbf{Code mean} and \textbf{Math mean} are computed as the arithmetic means of their respective seven task-level bits-per-byte (BPB) values, reported as $100\times\mathrm{BPB}$.

\subsection{Main results}
\label{sec:main_results}
In Table~\ref{tab:main_results}, we present the downstream performance of models pretrained over datasets of different selection strategies across three domains (text, code, and math) as well as the mean rank across these three domains. Overall, joint selection outperforms quality filtering, which in turn surpasses pure diversity-based methods. We further show that LevUCB performs best among the joint selection baseline methods. 

Specifically, consider DCLM-fastText as the quality scorer, all joint selection methods consistently outperform pure DCLM-fastText in Text Mean. Among them, LevUCB surpasses the joint selection baselines, DataMask and Quad, on all of the three domains, establishing itself as the superior approach for enhancing DCLM-fastText. Specifically, LevUCB with DCLM-fastText surpasses its pure-quality baseline by $0.62\%$ ($45.06$ vs. $44.44$) in Text Mean, and reduces the code bits-per-byte (BPB) by $0.30\%$ ($61.43$ vs. $61.73$) and the math BPB by $0.11\%$ ($74.50$ vs. $74.61$). 

Using Qurater-edu as an alternative quality scorer, we replicate the experiments and observe consistent results: LevUCB with Qurater-edu improves over its pure-quality baseline by $0.65\%$ ($45.04$ vs. $44.39$) in Text Mean, while reducing the code bits-per-byte (BPB) by $0.33\%$ ($61.47$ vs. $61.80$) and the math BPB by $0.68\%$ ($73.55$ vs. $74.23$). Overall, the two instantiations of LevUCB claim the first and second places among all compared methods, demonstrating exceptional data curation efficacy.

\begin{table}[tbp]
\caption{Downstream performance across multiple domain benchmarks. Best in bold. Accuracy (\%) is reported for Text mean (higher is better), and BPB ($\times 10^{-2}$) is reported for Code mean and Math mean (lower is better). Mean rank averages the ranks of the three domain means (lower is better).}
\label{tab:main_results}
\begin{center}
\begin{small}
\setlength{\tabcolsep}{2.9pt}
\renewcommand{\arraystretch}{1.5}
\begin{tabular}{@{}l|l|r|r|r|r@{}}
\noalign{\hrule height 0.75pt}
Category & Method & Text mean $\uparrow$ & Code mean $\downarrow$ & Math mean $\downarrow$ & Mean rank $\downarrow$ \\
\hline
Random & Random & $43.43_{(9)}$ & $62.44_{(9)}$ & $75.69_{(9)}$ & $9.00$ \\
\cline{1-2}
\multirow{2}{*}{Diversity} & DiSF & $44.04_{(7)}$ & $62.17_{(8)}$ & $75.32_{(8)}$ & $7.67$ \\
\cline{2-2}
 & FastLev & $43.89_{(8)}$ & $61.45_{(2)}$ & $74.87_{(7)}$ & $5.67$ \\
\cline{1-2}
\multirow{2}{*}{Quality} & Qurater-edu & $44.39_{(6)}$ & $61.80_{(6)}$ & $74.23_{(2)}$ & $4.67$ \\
\cline{2-6}
 & DCLM-fastText & $44.44_{(5)}$ & $61.73_{(5)}$ & $74.61_{(5)}$ & $5.00$ \\
\cline{1-2}
\multirow{2}{*}{Joint selection} & DataMask (DCLM-fastText) & $44.63_{(4)}$ & $62.17_{(7)}$ & $74.59_{(4)}$ & $5.00$ \\
\cline{2-2}
 & Quad (DCLM-fastText) & $44.67_{(3)}$ & $61.62_{(4)}$ & $74.63_{(6)}$ & $4.33$ \\
\cline{1-6}
\multirow{2}{*}{Joint Selection (Ours)} & LevUCB (DCLM-fastText) & $\mathbf{45.06}_{(1)}$ & $\mathbf{61.43}_{(1)}$ & $74.50_{(3)}$ & $\mathbf{1.67}$ \\
\cline{2-2}
 & LevUCB (Qurater-edu) & $45.04_{(2)}$ & $61.47_{(3)}$ & $\mathbf{73.55}_{(1)}$ & $2.00$ \\
\noalign{\hrule height 0.75pt}
\end{tabular}
\end{small}
\end{center}
\end{table}

\subsection{Efficiency analysis}

\begin{wrapfigure}{r}{0.32\linewidth}
\vspace{-10pt}
\centering
\includegraphics[width=\linewidth]{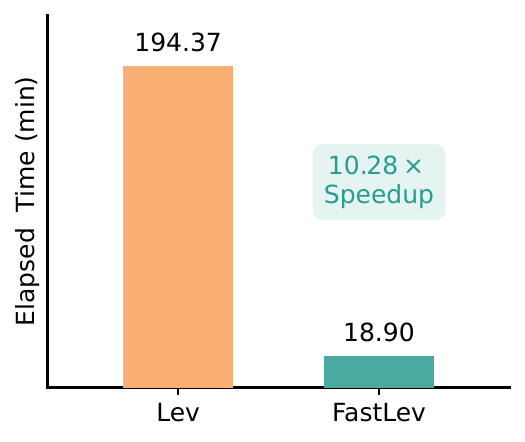}
\caption{Algorithm runtime on one CommonCrawl dump with a 40\% selection ratio.}
\label{fig:runtime_efficiency}
\vspace{-10pt}
\end{wrapfigure}

We compare the computational complexity of \textbf{FastLev} with the prior diversity-based method \textbf{Lev}~\citep{ma2026towards}, noting that \LevUCB{} and \FastLev{} share the same time complexity. Consider data selection within a single batch of size $B$. Given a selection ratio $\alpha$, both algorithms perform approximately $\lceil \alpha B \rceil$ iterations. Within each iteration, the time complexity of {Lev} is $O(Bd^2 + d^3)$ according to the analysis of~\citep{ma2026towards}. For \FastLev{}, each iteration comprises: (1) $O(B\log B)$ for sorting scores, (2) $O(d^2)$ for computing $g$, (3) $O(Bd)$ for updating the leverage scores of all candidate samples, and (4) $O(d^2)$ for updating the inverse Gram matrix. Consequently, \FastLev{} achieves a time complexity of $O(Bd + d^2)$ per iteration. Overall, this reduces the order of computational complexity with respect to the embedding dimension $d$ by one order of magnitude compared to {Lev}.

To validate this, we compare the actual runtime of the two algorithms applied to a single dump in the CommonCrawl corpus. We select 40\% of the documents from the dump using 8 NVIDIA RTX 5090 GPUs that process 8 files in parallel, with a batch size of 1024 similar to~\citep{ma2026towards}. Figure~\ref{fig:runtime_efficiency} shows that \FastLev{} reduces the runtime from 194.37 minutes to 18.90 minutes, achieving a $10.28\times$ speedup over Lev, consistent with the lower per-iteration complexity enabled by rank-one updates.

\subsection{Dataset attribution analysis}

\paragraph{Diversity measurements of the selected datasets.}
We evaluate the data diversity of subsets obtained by different methods through the Vendi Scores. Our comparison is divided into two groups. Using DCLM-fastText as the baseline quality filtering method, we compare the diversity gains of various joint selection methods against the pure quality baseline. Additionally, we compare the improvements of \FastLev{} against other diversity-based baselines. As shown in Table~\ref{tab:diversity_token_lengths}, \LevUCB{} achieves the best performance among all joint selection baselines in enhancing the data diversity of quality-oriented datasets, improving the Vendi Score by $5.82\%$ over DCLM-fastText ($187.52$ vs. $177.20$). Furthermore, among the diversity-based methods, \FastLev{} improves the Vendi Score by $4.54\%$ over the strongest baseline \textsc{Lev} ($211.46$ vs. $202.28$), establishing it as the most effective method for dataset diversification.

\paragraph{Token length biases.}
We analyze the token lengths of the datasets selected by different methods to examine whether any length bias exists. Specifically, taking random sampling as the baseline, we evaluate three groups of data selection strategies driven by quality, diversity, and joint selection, respectively. Table~\ref{tab:diversity_token_lengths} also reports the average token length of selected documents, computed as the total number of tokens divided by the number of selected documents. The results demonstrate that the average token lengths of samples selected by diversity-based methods are comparable to yet slightly higher than that of random sampling. In contrast, both quality-based methods yield significantly higher average lengths, with \textbf{DCLM-fastText} exhibiting a notable increase of $43.6\%$, because high-quality sources such as Wikipedia predominantly consist of well-structured, knowledge-dense long-form text. Furthermore, we observe that the sample lengths selected by joint selection methods are primarily governed by the corresponding quality scorers. Based on these three findings, we conclude that the token length bias in joint selection methods is predominantly inherited from their underlying quality scorers rather than introduced by the diversity components.


\begin{table}[htbp]
\caption{Dataset diversity and token length comparison. Token increase is relative to Random.}
\label{tab:diversity_token_lengths}
\renewcommand{\arraystretch}{1.5}
\begin{center}
\begin{small}
\begin{tabular}{@{}l|l|r|r|r@{}}
\noalign{\hrule height 0.75pt}
Category & Method & Vendi Score $\uparrow$ & Token length & Token increase \\
\hline
{Baseline} & Random & $168.06$ & $839$ & $0.0\%$ \\
\cline{1-5}
\multirow{2}{*}{Quality} & DCLM-fastText & $177.20$ & $1205$ & $+43.6\%$ \\
\cline{2-2}
 & Qurater-edu & $169.99$ & $903$ & $+7.6\%$ \\
\cline{1-5}
\multirow{4}{*}{Joint Selection} & Quad (DCLM-fastText) & $178.43$ & $1248$ & $+48.8\%$ \\
\cline{2-2}
 & DataMask (DCLM-fastText) & $182.21$ & $1184$ & $+41.1\%$ \\
\cline{2-2}
 & LevUCB (DCLM-fastText) & $\mathbf{187.52}$ & $1173$ & $+39.8\%$ \\
\cline{2-2}
 & LevUCB (Qurater-edu) & $184.22$ & $910$ & $+8.5\%$ \\
\cline{1-5}
\multirow{3}{*}{Diversity} & DiSF & $186.48$ & $842$ & $+0.4\%$ \\
\cline{2-2}
 & Lev & $202.28$ & $859$ & $+2.4\%$ \\
\cline{2-2}
 & FastLev & $\mathbf{211.46}$ & $873$ & $+4.1\%$ \\
\noalign{\hrule height 0.75pt}
\end{tabular}
\end{small}
\end{center}
\vspace{-10pt}
\end{table}

\subsection{Ablation study}
\paragraph{UCB parameter $\beta$.}
Instead of tuning the UCB parameter via traversal, we examine the relationship between different exploration strengths $\beta$ and the subset overlap between \LevUCB{} and the pure quality method. Consequently, in practice, we first determine a target overlap proportion and subsequently solve for the corresponding $\beta$. Intuitively, in Eq.~(\ref{eq:score}), a larger $\beta$ assigns a higher weight to the leverage score, resulting in a higher overlap between the selected subset and pure leverage score sampling. Therefore, the overlap between the subset selected by \LevUCB{} and that selected by the pure quality method decreases monotonically as $\beta$ increases. Specifically, $\beta = 0$ corresponds to pure quality selection, whereas $\beta \to \infty$ corresponds to pure diversity selection. For each evaluation, we select a specific $\beta$, execute \LevUCB{} on a fixed small data subset, and compute the overlap with the dataset chosen by the pure quality baseline. By repeating this process across a range of $\beta$ values, we can efficiently locate the corresponding $\beta$ for any target overlap ratio using binary search. Finally, we apply this determined $\beta$ value to the full-scale data selection.

\begin{figure}[tbp]
\begin{center}
\includegraphics[width=\textwidth]{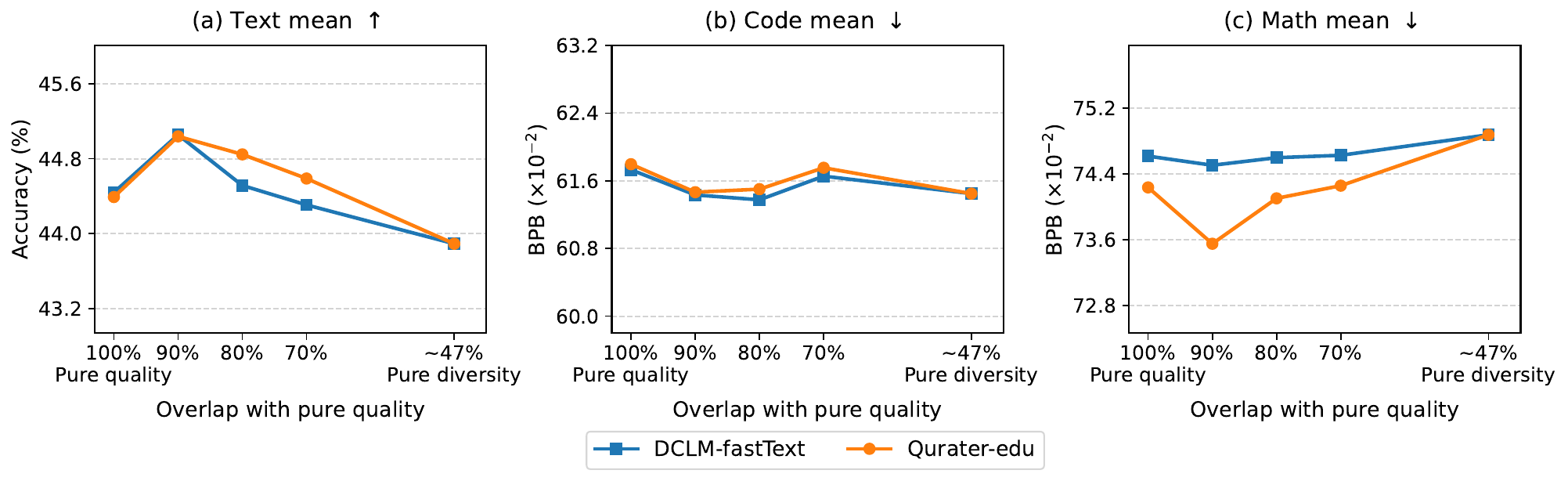}
\end{center}
\caption{Ablation results over the exploration parameter $\beta$.}
\label{fig:beta_ablation}
\end{figure}

Figure~\ref{fig:beta_ablation} illustrates the benchmark performance of \LevUCB{} across three domains under various overlap proportions, using two different quality scorers. The results show that, among the overlap proportions considered, $90\%$ is the optimal operating point for Text mean and Math mean, while also achieving near-optimal performance on Code mean. Compared to the pure quality method, the $90\%$ overlap yields superior performance across all three domains. As the overlap exceeds $90\%$, model performance degrades mildly, eventually converging to the performance level of the pure diversity method. In summary, we recommend and adopt the $90\%$ overlap value in our main experiments.

\begin{figure}[tbp]
\begin{center}
\includegraphics[width=\textwidth]{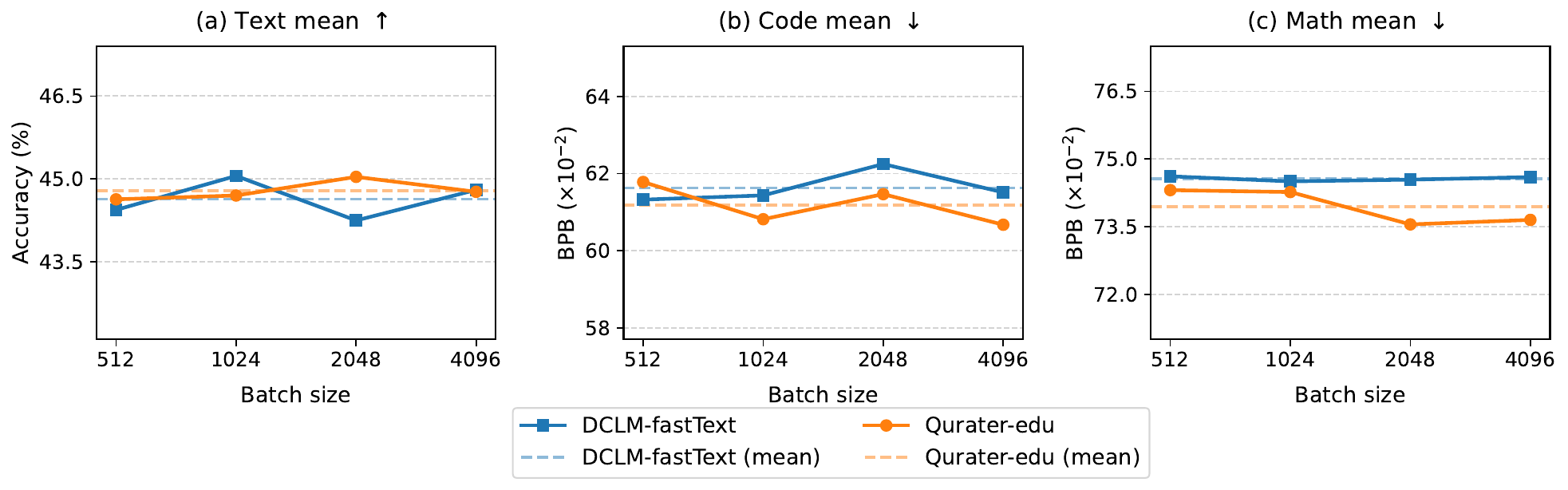}
\end{center}
\caption{Ablation results over selection batch size $B$.}
\label{fig:batchsize_ablation}
\end{figure}

\paragraph{Batch size.}
We evaluate the sensitivity of \LevUCB{} to the batch size $B$. For each evaluated batch size, we set the exploration parameter $\beta$ to the value that achieves a $90\%$ overlap with pure quality selection. In Figure~\ref{fig:batchsize_ablation}, the model performance does not exhibit consistent monotonicity across the three evaluation domains for both quality scorers. Overall, we conclude that the algorithm is insensitive to the batch size, consistent with the findings on pure leverage score sampling in~\citep{ma2026towards}. In our main experiments, we set $B = 1024$ for DCLM-fastText and $B = 2048$ for Qurater-edu, respectively. Each corresponds to their optimal points in Text mean.

\section{Conclusion}
We present \LevUCB{}, a learning-free joint data selection method that augments quality scores with a leverage-based semantic exploration bonus to prioritize semantically underrepresented samples. Empirically, \LevUCB{} increases dataset diversity, improves general language ability, and reduces code and math BPB over the quality-only baselines. Focusing on diversity only, we propose a stronger and faster method \FastLev{}, which achieves a $10.28\times$ speedup over Lev but achieves better diversification performance. These findings highlight the complementary role of sample-level semantic exploration in quality filtering and provide a practical approach to integrating quality and diversity in pretraining data curation.

\newpage
\bibliographystyle{plain}
\bibliography{references}

\clearpage
\appendix
\section{Complete description of \FastLev{}}

Algorithm~\ref{alg:fastlev_sampling} presents the complete \FastLev{} procedure. At each iteration, the algorithm selects the remaining document with the highest leverage score and applies the exact updates in Theorem~\ref{updateG}.

\begin{algorithm}[htbp]
\caption{FastLev}
\label{alg:fastlev_sampling}
\small
\begin{algorithmic}[1]
\STATE \textbf{Input:} Sample embeddings $\{z_i\}_{i=1}^D$, selection ratio $\alpha$, batch size $B$, regularization parameter $\lambda>0$
\STATE Partition indices into batches $\{\mathcal B_m\}_{m=1}^M$ of size $B$
\STATE $\mathcal S\leftarrow\emptyset$
\FOR{each batch $\mathcal B_m$}
  \STATE $\mathcal S_m\leftarrow\emptyset$, $H\leftarrow\lambda^{-1}I_d$, $\ell_i\leftarrow1/\lambda$ for $i\in\mathcal B_m$ \COMMENT{initialization}
  \WHILE{$|\mathcal S_m|<\lceil\alpha B\rceil$}
    \STATE $j\leftarrow$ index with the highest leverage score in $\mathcal B_m\setminus\mathcal S_m$ 
    \STATE $g\leftarrow Hz_j$, $\delta\leftarrow1+z_j^\top g$ 
    \STATE $\ell_i\leftarrow\ell_i-(z_i^\top g)^2/\delta$ for all $i\in\mathcal B_m$ \COMMENT{update leverage scores}
    \STATE $H\leftarrow H-gg^\top/\delta$ \COMMENT{update inverse Gram matrix}
    \STATE $\mathcal S_m\leftarrow\mathcal S_m\cup\mathcal \{j\}$ \COMMENT{update selected subset}
  \ENDWHILE
  \STATE $\mathcal S\leftarrow\mathcal S\cup\mathcal S_m$
\ENDFOR
\STATE \textbf{return} $\mathcal S$
\end{algorithmic}
\end{algorithm}

\section{Experimental details}

\subsection{Model architecture and training configuration}
\label{model_details}
We pretrain all 1.1B-parameter models on 100B tokens using Megatron~\citep{shoeybi2020megatronlmtrainingmultibillionparameter}. With a batch size of 1024 sequences and a context length of 2048 tokens, this budget corresponds to 47,683 training iterations. Table~\ref{tab:llama31_1p1b_pretrain} summarizes the model architecture and optimization hyperparameters. We tokenize the selected corpora and store them in Megatron-compatible binary format for distributed pretraining. The resulting checkpoints are converted to Hugging Face format and evaluated with OLMES under a common evaluation protocol.

\begin{table}[ht]
\centering
\renewcommand{\arraystretch}{1.2}
\caption{Architecture and training hyperparameters of the 1.1B-parameter Llama 3.1 model.}
\vspace{10pt}
\label{tab:llama31_1p1b_pretrain}
\begin{tabular}{ll}
\toprule
Hyperparameter & Value \\
\midrule
Parameter count & 1,143,556,096 \\
Hidden size & 2048 \\
Intermediate hidden size & 4096 \\
Context length & 2048 \\
Attention heads & 32 \\
Transformer layers & 20 \\
Minimum learning rate & 4e-5 \\
Maximum learning rate & 4e-4 \\
Optimizer $\beta_1$ & 0.9 \\
Optimizer $\beta_2$ & 0.95 \\
Warmup steps & 1000 \\
Batch size & 1024$\times$2048 tokens \\
Weight decay & 0.1 \\
Activation function & SwiGLU \\
Gradient clipping threshold & 1.0 \\
\bottomrule
\end{tabular}
\end{table}

\section{Proofs and additional geometric interpretation}
\label{app:proofs}
We present proofs of the three propositions, the Sherman--Morrison lemma, and the update theorem in their order of appearance in the main text, followed by additional geometric interpretations.

\subsection{Optimistic envelope}
\begin{proof}[Proof of Proposition~\ref{prop:ofu}]
Let $z=\phi(c)$ and $v=G_n^{1/2}\theta$. Since $G_n\succ0$, the constraint is equivalent to $\|v\|_2\leq \alpha_n$. By the Cauchy--Schwarz inequality,
\[
 z^\top\theta=(G_n^{-1/2}z)^\top v
 \leq \alpha_n\|G_n^{-1/2}z\|_2
 =\alpha_n\sqrt{z^\top G_n^{-1}z}.
\]
For $z\neq0$, equality is attained by
$\theta=\alpha_nG_n^{-1}z/\sqrt{z^\top G_n^{-1}z}$.
The cases $z=0$ and $\alpha_n=0$ are immediate. Adding the fixed quality score $q(c)$ proves Equation~\eqref{eq:ofu}.
\end{proof}

\paragraph{Interpretation of optimism.}
The ellipsoid in Proposition~\ref{prop:ofu} is constructed from the selected document embeddings and a specified exploration radius. The result therefore characterizes an optimistic envelope over a prescribed class of linear corrections to the quality score. Because this class is not estimated from observed rewards, the identity alone does not establish calibrated confidence intervals for downstream utility or a bandit regret guarantee.

\subsection{Log-determinant marginal gain}
\begin{proof}[Proof of Proposition~\ref{prop:logdet}]
The matrix determinant lemma gives
\[
 \det(G_n+zz^\top)=\det(G_n)(1+z^\top G_n^{-1}z).
\]
Both factors are positive because $G_n\succ0$. Taking logarithms and using $\ell_n^\lambda(z)=z^\top G_n^{-1}z$ proves Equation~\eqref{eq:logdet}.
\end{proof}

\subsection{Spectral interpretation}
\begin{proof}[Proof of Proposition~\ref{lem:spectral}]
Diagonalizing $G_n$ in the eigenbasis of $X_n^\top X_n$ gives
$G_n^{-1}=V\operatorname{diag}((\sigma_j^2+\lambda)^{-1})V^\top$.
Substitution into $\ell_n^\lambda(z)=z^\top G_n^{-1}z$ gives the spectral expansion in Equation~\eqref{eq:spectral}. Each row of $X_n$ has unit norm, so
$\sum_j\sigma_j^2=\tr(X_n^\top X_n)=n$. Since $V$ is orthogonal,
$\sum_j\widetilde z_j^2=\|z\|_2^2=1$.
\end{proof}

\subsection{Sherman--Morrison identity}
\begin{proof}[Proof of Lemma~\ref{SMW}]
Set $H=G^{-1}$ and $s=z^\top Hz$. Direct multiplication yields
\[
 (G+zz^\top)\left(H-\frac{Hzz^\top H}{1+s}\right)
 =I+zz^\top H-\frac{zz^\top H+szz^\top H}{1+s}=I.
\]
Since $G\succ0$, we have $s\geq0$ and $1+s>0$. The proposed matrix is therefore the inverse of $G+zz^\top$, establishing Equation~\eqref{eq:smw}.
\end{proof}

\subsection{Inverse Gram matrix and leverage score updates}
\begin{proof}[Proof of Theorem~\ref{updateG}]
Applying Lemma~\ref{SMW} to $G=G_n$ and the newly selected embedding $z^*$, with $g=G_n^{-1}z^*$ and $\ell_n^\lambda(z^*)=(z^*)^\top G_n^{-1}z^*$, gives Equation~\eqref{eq:inverse_update}. For any candidate $z$, the corresponding quadratic form is
\[
 z^\top G_{n+1}^{-1}z
 =z^\top G_n^{-1}z
 -\frac{(z^\top g)^2}{1+\ell_n^\lambda(z^*)},
\]
which is Equation~\eqref{eq:leverage_update}. The subtracted term is nonnegative, so each candidate's leverage score is nonincreasing after an update. For $z=z^*$, the update reduces to $\ell_{n+1}^\lambda(z^*)=\ell_n^\lambda(z^*)/(1+\ell_n^\lambda(z^*))$.
\end{proof}

\subsection{Additional geometric interpretation}
\paragraph{Directional count interpretation.}
Suppose the selected embeddings are standard basis vectors, and let $n_j$ denote the number aligned with $e_j$. Then
\[
 G_n=\operatorname{diag}(\lambda+n_1,\ldots,\lambda+n_d),
 \qquad\ell_n^\lambda(z)=\sum_{j=1}^d\frac{z_j^2}{\lambda+n_j}.
\]
For $z=e_j$, $\sqrt{\ell_n^\lambda(z)}=(\lambda+n_j)^{-1/2}$ is the inverse square root of a regularized directional count. For general embeddings, the score combines contributions across directions continuously. This provides an analogue of count-based exploration in embedding space without requiring discrete semantic clusters or observed rewards.

\paragraph{Symmetry induced by the embedding representation.}
If two candidates have the same quality and embeddings $z$ and $-z$, they receive identical selection scores because leverage is quadratic. More generally, the bonus cannot distinguish documents with identical embeddings. Sample-level selection thus refers to the granularity of score evaluation; its semantic resolution depends on the embedding representation.

\section{Detailed experimental results}
\label{app:detailed_results}
The following tables report detailed results for the checkpoints evaluated in Table~\ref{tab:main_results}, using the same 100B-token training budget and evaluation protocol. Results for \DataMask{} and \Quad{} are averaged over three configurations. Text scores are reported on a 0--100 scale, while code and math scores are reported as BPB $\times100$. Ranks are computed from unrounded scores.

\subsection{Text results by category}
\begin{table}[htbp]
\caption{Text performance by evaluation category (0--100 scale; higher is better). Text Mean averages all 15 tasks; reading comprehension, world knowledge, and commonsense reasoning average 4, 5, and 6 tasks, respectively. Rank subscripts and boldface follow the conventions in Table~\ref{tab:main_results}.}
\label{tab:text_groups}
\begin{center}
\begin{small}
\setlength{\tabcolsep}{3pt}
\renewcommand{\arraystretch}{1.12}
\begin{tabular*}{\textwidth}{@{\extracolsep{\fill}}lrrrr@{}}
\toprule
Method & Text mean $\uparrow$ & Reading $\uparrow$ & Knowledge $\uparrow$ & Reasoning $\uparrow$ \\
\midrule
Random & $43.43_{(9)}$ & $40.83_{(9)}$ & $36.83_{(9)}$ & $50.67_{(9)}$ \\
DiSF & $44.04_{(7)}$ & $41.23_{(7)}$ & $37.20_{(8)}$ & $51.60_{(6)}$ \\
FastLev & $43.89_{(8)}$ & $41.13_{(8)}$ & $37.43_{(7)}$ & $51.12_{(8)}$ \\
DCLM-fastText & $44.44_{(5)}$ & $41.80_{(3)}$ & $37.73_{(6)}$ & $51.79_{(5)}$ \\
Qurater-edu & $44.39_{(6)}$ & $41.47_{(5)}$ & $38.50_{(4)}$ & $51.25_{(7)}$ \\
DataMask & $44.63_{(4)}$ & $41.65_{(4)}$ & $38.34_{(5)}$ & $51.85_{(3)}$ \\
Quad & $44.67_{(3)}$ & $41.42_{(6)}$ & $38.71_{(3)}$ & $51.81_{(4)}$ \\
\midrule
LevUCB (DCLM-fastText) & $\mathbf{45.06}_{(1)}$ & $\mathbf{42.42}_{(1)}$ & $38.80_{(2)}$ & $52.03_{(2)}$ \\
LevUCB (Qurater-edu) & $45.04_{(2)}$ & $42.00_{(2)}$ & $\mathbf{39.06}_{(1)}$ & $\mathbf{52.05}_{(1)}$ \\
\bottomrule
\end{tabular*}
\end{small}
\end{center}
\end{table}

\clearpage
\subsection{Individual text-task results}
\begin{table}[htbp]
\caption{Task-level text performance (0--100 scale; higher is better). Each task uses the primary metric specified by its OLMES evaluation configuration. ARC-Easy is excluded from the 15-task mean. Parenthesized subscripts denote ranks among the reported methods, computed before rounding with ties assigned the minimum rank. Boldface indicates the best score in each column.}
\label{tab:text_tasks}
\begin{center}
\textbf{Reading}\par\smallskip
\begin{scriptsize}
\setlength{\tabcolsep}{3pt}
\renewcommand{\arraystretch}{1.12}
\begin{tabular*}{\textwidth}{@{\extracolsep{\fill}}lrrrr@{}}
\toprule
Method & RACE-M & RACE-H & SQuAD & DROP \\
\midrule
Random & $46.10_{(8)}$ & $37.21_{(5)}$ & $54.31_{(9)}$ & $25.69_{(9)}$ \\
DiSF & $46.45_{(6)}$ & $36.69_{(9)}$ & $55.54_{(5)}$ & $26.26_{(7)}$ \\
FastLev & $46.66_{(2)}$ & $37.38_{(3)}$ & $54.72_{(8)}$ & $25.78_{(8)}$ \\
DCLM-fastText & $46.17_{(7)}$ & $37.06_{(7)}$ & $56.55_{(3)}$ & $\mathbf{27.43}_{(1)}$ \\
Qurater-edu & $46.03_{(9)}$ & $37.21_{(5)}$ & $55.96_{(4)}$ & $26.68_{(4)}$ \\
DataMask & $46.54_{(4)}$ & $37.80_{(2)}$ & $55.44_{(6)}$ & $26.83_{(3)}$ \\
Quad & $\mathbf{46.84}_{(1)}$ & $37.22_{(4)}$ & $54.93_{(7)}$ & $26.68_{(4)}$ \\
\midrule
LevUCB (DCLM-fastText) & $46.52_{(5)}$ & $\mathbf{39.24}_{(1)}$ & $56.70_{(2)}$ & $27.23_{(2)}$ \\
LevUCB (Qurater-edu) & $46.66_{(2)}$ & $37.06_{(7)}$ & $\mathbf{57.75}_{(1)}$ & $26.53_{(6)}$ \\
\bottomrule
\end{tabular*}
\end{scriptsize}
\par\medskip
\textbf{Knowledge}\par\smallskip
\begin{scriptsize}
\setlength{\tabcolsep}{3pt}
\renewcommand{\arraystretch}{1.12}
\begin{tabular*}{\textwidth}{@{\extracolsep{\fill}}lrrrrr@{}}
\toprule
Method & NQ & KQA Pro & Jeopardy & SciQ & MedQA \\
\midrule
Random & $25.36_{(9)}$ & $34.75_{(2)}$ & $37.68_{(6)}$ & $64.20_{(9)}$ & $22.15_{(5)}$ \\
DiSF & $25.42_{(8)}$ & $33.05_{(6)}$ & $36.35_{(9)}$ & $68.80_{(7)}$ & $22.39_{(4)}$ \\
FastLev & $26.02_{(6)}$ & $32.85_{(7)}$ & $37.59_{(7)}$ & $68.60_{(8)}$ & $22.07_{(6)}$ \\
DCLM-fastText & $26.45_{(3)}$ & $31.95_{(9)}$ & $37.40_{(8)}$ & $70.00_{(5)}$ & $22.86_{(2)}$ \\
Qurater-edu & $\mathbf{26.94}_{(1)}$ & $32.64_{(8)}$ & $40.35_{(2)}$ & $70.10_{(4)}$ & $22.47_{(3)}$ \\
DataMask & $26.15_{(5)}$ & $34.31_{(4)}$ & $39.97_{(4)}$ & $69.77_{(6)}$ & $21.50_{(8)}$ \\
Quad & $26.81_{(2)}$ & $34.69_{(3)}$ & $39.78_{(5)}$ & $70.57_{(3)}$ & $21.68_{(7)}$ \\
\midrule
LevUCB (DCLM-fastText) & $25.96_{(7)}$ & $33.70_{(5)}$ & $40.21_{(3)}$ & $71.10_{(2)}$ & $\mathbf{23.02}_{(1)}$ \\
LevUCB (Qurater-edu) & $26.30_{(4)}$ & $\mathbf{35.27}_{(1)}$ & $\mathbf{41.02}_{(1)}$ & $\mathbf{71.50}_{(1)}$ & $21.21_{(9)}$ \\
\bottomrule
\end{tabular*}
\end{scriptsize}
\par\medskip
\textbf{Reasoning}\par\smallskip
\begin{scriptsize}
\setlength{\tabcolsep}{3pt}
\renewcommand{\arraystretch}{1.12}
\begin{tabular*}{\textwidth}{@{\extracolsep{\fill}}lrrrrrr@{}}
\toprule
Method & ARC-C & WinoGrande & HellaSwag & PIQA & CSQA & Social IQa \\
\midrule
Random & $32.59_{(9)}$ & $52.80_{(9)}$ & $50.40_{(9)}$ & $\mathbf{71.40}_{(1)}$ & $48.65_{(9)}$ & $48.20_{(3)}$ \\
DiSF & $34.81_{(3)}$ & $53.35_{(8)}$ & $50.80_{(8)}$ & $70.60_{(3)}$ & $50.86_{(4)}$ & $\mathbf{49.20}_{(1)}$ \\
FastLev & $33.45_{(7)}$ & $54.70_{(5)}$ & $52.60_{(4)}$ & $70.10_{(7)}$ & $49.96_{(7)}$ & $45.90_{(9)}$ \\
DCLM-fastText & $35.75_{(2)}$ & $55.09_{(3)}$ & $52.40_{(6)}$ & $68.40_{(9)}$ & $52.17_{(2)}$ & $46.90_{(7)}$ \\
Qurater-edu & $33.19_{(8)}$ & $53.59_{(7)}$ & $\mathbf{53.30}_{(1)}$ & $70.30_{(5)}$ & $50.70_{(5)}$ & $46.40_{(8)}$ \\
DataMask & $34.02_{(6)}$ & $55.43_{(2)}$ & $52.53_{(5)}$ & $70.30_{(5)}$ & $51.57_{(3)}$ & $47.27_{(6)}$ \\
Quad & $34.10_{(4)}$ & $54.96_{(4)}$ & $51.97_{(7)}$ & $70.03_{(8)}$ & $\mathbf{52.25}_{(1)}$ & $47.57_{(5)}$ \\
\midrule
LevUCB (DCLM-fastText) & $34.04_{(5)}$ & $\mathbf{56.35}_{(1)}$ & $52.70_{(2)}$ & $70.40_{(4)}$ & $50.37_{(6)}$ & $48.30_{(2)}$ \\
LevUCB (Qurater-edu) & $\mathbf{36.60}_{(1)}$ & $53.75_{(6)}$ & $52.70_{(2)}$ & $\mathbf{71.40}_{(1)}$ & $49.63_{(8)}$ & $48.20_{(3)}$ \\
\bottomrule
\end{tabular*}
\end{scriptsize}
\par\medskip
\end{center}
\end{table}

\clearpage
\subsection{Individual code-task results}
\begin{table}[htbp]
\caption{Task-level code performance on HumanEval and six multilingual MBPP tasks, reported as BPB $\times 100$ (lower is better). The mean averages all seven tasks. Parenthesized subscripts denote ranks among the reported methods, computed before rounding with ties assigned the minimum rank. Boldface indicates the best score in each column.}
\label{tab:code_tasks}
\begin{center}
\begin{scriptsize}
\setlength{\tabcolsep}{3pt}
\renewcommand{\arraystretch}{1.12}
\begin{tabular*}{\textwidth}{@{\extracolsep{\fill}}lrrrrrrrr@{}}
\toprule
Method & Mean & HumanEval & Python & Ruby & Go & Java & JavaScript & PHP \\
\midrule
Random & $62.44_{(9)}$ & $54.68_{(5)}$ & $88.24_{(9)}$ & $88.39_{(9)}$ & $\mathbf{58.80}_{(1)}$ & $37.71_{(9)}$ & $59.59_{(9)}$ & $49.67_{(3)}$ \\
DiSF & $62.17_{(8)}$ & $54.79_{(7)}$ & $86.52_{(8)}$ & $86.67_{(4)}$ & $60.72_{(4)}$ & $37.50_{(6)}$ & $\mathbf{57.13}_{(1)}$ & $51.87_{(7)}$ \\
FastLev & $61.45_{(2)}$ & $54.63_{(4)}$ & $84.20_{(3)}$ & $85.58_{(3)}$ & $59.04_{(2)}$ & $37.08_{(4)}$ & $58.66_{(8)}$ & $50.95_{(5)}$ \\
DCLM-fastText & $61.73_{(5)}$ & $54.95_{(9)}$ & $83.81_{(2)}$ & $85.43_{(2)}$ & $63.08_{(9)}$ & $\mathbf{36.20}_{(1)}$ & $57.13_{(2)}$ & $51.51_{(6)}$ \\
Qurater-edu & $61.80_{(6)}$ & $54.80_{(8)}$ & $84.45_{(5)}$ & $87.03_{(5)}$ & $62.96_{(8)}$ & $37.53_{(7)}$ & $57.25_{(3)}$ & $\mathbf{48.56}_{(1)}$ \\
DataMask & $62.17_{(7)}$ & $52.89_{(2)}$ & $84.78_{(7)}$ & $88.23_{(8)}$ & $61.27_{(5)}$ & $37.08_{(3)}$ & $58.05_{(5)}$ & $52.87_{(9)}$ \\
Quad & $61.62_{(4)}$ & $53.00_{(3)}$ & $\mathbf{83.13}_{(1)}$ & $87.93_{(7)}$ & $61.43_{(6)}$ & $36.97_{(2)}$ & $58.65_{(7)}$ & $50.22_{(4)}$ \\
\midrule
LevUCB (DCLM-fastText) & $\mathbf{61.43}_{(1)}$ & $54.68_{(6)}$ & $84.67_{(6)}$ & $87.28_{(6)}$ & $59.29_{(3)}$ & $37.46_{(5)}$ & $57.87_{(4)}$ & $48.78_{(2)}$ \\
LevUCB (Qurater-edu) & $61.47_{(3)}$ & $\mathbf{52.16}_{(1)}$ & $84.28_{(4)}$ & $\mathbf{82.57}_{(1)}$ & $62.56_{(7)}$ & $37.56_{(8)}$ & $58.33_{(6)}$ & $52.80_{(8)}$ \\
\bottomrule
\end{tabular*}
\end{scriptsize}
\end{center}
\end{table}

\subsection{Individual math-task results}
\begin{table}[htbp]
\caption{Task-level math performance across the seven MATH subjects, reported as BPB $\times 100$ (lower is better). The mean averages all seven subjects. Parenthesized subscripts denote ranks among the reported methods, computed before rounding with ties assigned the minimum rank. Boldface indicates the best score in each column.}
\label{tab:math_tasks}
\begin{center}
\begin{scriptsize}
\setlength{\tabcolsep}{3pt}
\renewcommand{\arraystretch}{1.12}
\begin{tabular*}{\textwidth}{@{\extracolsep{\fill}}lrrrrrrrr@{}}
\toprule
Method & Mean & Algebra & \makecell{Counting/\\probability} & Geometry & \makecell{Intermediate\\algebra} & \makecell{Number\\theory} & Prealgebra & Precalculus \\
\midrule
Random & $75.69_{(9)}$ & $81.10_{(9)}$ & $72.00_{(9)}$ & $77.67_{(9)}$ & $77.67_{(8)}$ & $83.37_{(9)}$ & $73.90_{(9)}$ & $64.13_{(5)}$ \\
DiSF & $75.32_{(8)}$ & $80.14_{(8)}$ & $71.71_{(8)}$ & $77.48_{(8)}$ & $77.67_{(9)}$ & $82.28_{(8)}$ & $73.17_{(8)}$ & $64.82_{(9)}$ \\
FastLev & $74.87_{(7)}$ & $79.72_{(7)}$ & $70.94_{(5)}$ & $77.21_{(7)}$ & $77.43_{(6)}$ & $81.70_{(7)}$ & $72.58_{(6)}$ & $64.52_{(8)}$ \\
DCLM-fastText & $74.61_{(5)}$ & $79.67_{(5)}$ & $70.98_{(6)}$ & $76.61_{(6)}$ & $77.28_{(4)}$ & $81.44_{(4)}$ & $72.53_{(5)}$ & $63.81_{(4)}$ \\
Qurater-edu & $74.23_{(2)}$ & $79.14_{(2)}$ & $70.68_{(2)}$ & $75.86_{(2)}$ & $76.74_{(2)}$ & $81.36_{(3)}$ & $72.17_{(2)}$ & $63.68_{(2)}$ \\
DataMask & $74.59_{(4)}$ & $79.31_{(3)}$ & $70.83_{(4)}$ & $76.47_{(3)}$ & $77.47_{(7)}$ & $81.54_{(6)}$ & $72.21_{(3)}$ & $64.29_{(7)}$ \\
Quad & $74.63_{(6)}$ & $79.69_{(6)}$ & $70.71_{(3)}$ & $76.56_{(5)}$ & $77.31_{(5)}$ & $81.48_{(5)}$ & $72.53_{(4)}$ & $64.15_{(6)}$ \\
\midrule
LevUCB (DCLM-fastText) & $74.50_{(3)}$ & $79.42_{(4)}$ & $71.05_{(7)}$ & $76.48_{(4)}$ & $76.87_{(3)}$ & $81.31_{(2)}$ & $72.63_{(7)}$ & $63.77_{(3)}$ \\
LevUCB (Qurater-edu) & $\mathbf{73.55}_{(1)}$ & $\mathbf{78.55}_{(1)}$ & $\mathbf{70.26}_{(1)}$ & $\mathbf{74.99}_{(1)}$ & $\mathbf{76.31}_{(1)}$ & $\mathbf{80.96}_{(1)}$ & $\mathbf{71.40}_{(1)}$ & $\mathbf{62.39}_{(1)}$ \\
\bottomrule
\end{tabular*}
\end{scriptsize}
\end{center}
\end{table}

\end{document}